\documentclass[conference]{IEEEtran}
\IEEEoverridecommandlockouts
\usepackage{amsmath, amssymb, amsfonts}
\usepackage{algorithmic}
\usepackage{array}
\usepackage[caption=false,font=normalsize,labelfont=sf,textfont=sf]{subfig}
\usepackage{textcomp}
\usepackage{stfloats}
\usepackage{xcolor}
\usepackage{url}
\usepackage[table]{xcolor}
\usepackage{verbatim}
\usepackage{booktabs, multirow,graphicx}
\usepackage{graphicx}
\def\BibTeX{{\rm B\kern-.05em{\sc i\kern-.025em b}\kern-.08em
    T\kern-.1667em\lower.7ex\hbox{E}\kern-.125emX}}

\usepackage{balance}
\begin{document}
\title{\vspace{-0pt}Time-Domain Similarity Search on a Reconfigurable CAM with Latch-Based Top-1 and Fixed-Radius Selection \vspace{-10pt}}

\author{
    \IEEEauthorblockN{
        Md Mizanur Rahaman Nayan, 
        Azad J Naeemi
    }
    \IEEEauthorblockA{
        Department of Electrical and Computer Engineering, Georgia Institute of Technology, Atlanta, GA, USA
        \\
        Email: \{mnayan6, azad\}@gatech.edu, 
    }
    \vspace{-15pt}
}





\maketitle

\begin{abstract}
Similarity search includes pairwise distance computation followed by top candidate selection, is critical in any classification tasks spanning classical machine learning to advanced large language model. In this work, we present an energy efficient, fast and scalable time-domain similarity search engine with three contributions. First, a reconfigurable chunk interconnect supports variable vector dimensions with multiple connection configurations, reducing transmission-gate count by $79.2\%$ versus all-to-all connection for $16$ CAM chunks with $4$ max connection per row. Second, a top-1 selection circuit operates directly on time-domain distances, using triggered level-sensitive latches that require fewer transistors than edge-triggered latches and provide a tunable latching window. Third, a counter-controlled latching window enables fixed-radius search, retrieving all neighbors within a programmable time-distance of the top-1 candidate. Implemented in TSMC $28nm$, we achieves $2.1 ns$ latency and $0.51 pJ/search$, with $7.4\times$ lower energy and $17.4\times$ smaller area than Winner-Takes-All (WTA) tree baseline at matched accuracy of $92\%$ on CIFAR-10.
\end{abstract}


\vspace{-5pt}
\section{Introduction}
\label{sec:intro}

\begin{figure}[t]
    \centering
    \vspace{-5pt}
    \includegraphics[width=0.6\linewidth]{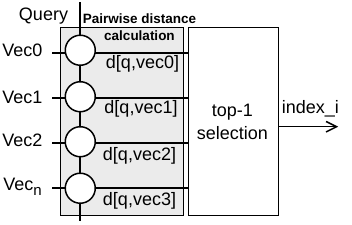}
    \vspace{-10pt}
    \caption{Similarity search: pairwise distance computation between the
    query and all candidates, followed by selection of the most similar
    candidate.}
    \vspace{-15pt}
    \label{fig:simSearch}
\end{figure}

Similarity search, which finds the candidate in a pool most similar to a
query, is a core operation in classification and retrieval workloads,
from classical nearest-neighbor classifiers to retrieval in modern large
language model (LLM) pipelines. As illustrated in Fig.~\ref{fig:simSearch},
it comprises two stages: (i)~computing the distance between the query and
every candidate, and (ii)~selecting the candidate with the smallest
distance. Both stages scale with the size of the candidate pool, making
similarity search a dominant cost in energy- and latency-constrained
edge deployments.

\begin{figure}[t]
    \centering
    \vspace{-10pt}
    \includegraphics[width=\linewidth]{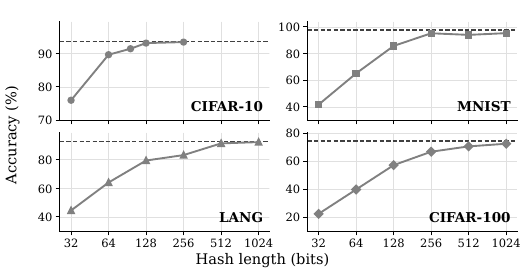}
    \vspace{-20pt}
    \caption{Classification accuracy versus LSH hash length across
    datasets. Dashed lines denote full-precision accuracy.}
    \label{fig:accHash}
    \vspace{-15pt}
\end{figure}

The distance stage is most commonly implemented with dot-product, cosine,
or Hamming distance. Dot-product and cosine distance require
high-precision multiply-accumulate operations, whereas Hamming distance
requires only bitwise XOR and population count. This makes it well suited
to in-memory computation on resource-constrained edge
hardware~\cite{ref_hdc1, deepcam23, ni19, zhou2025charge}. Locality-sensitive hashing (LSH)
closes most of the accuracy gap by mapping real-valued feature vectors to
binary codes whose Hamming distance approximates the original
similarity~\cite{shinde10, ni19}. The hash length, however, sets a
trade-off between accuracy and search energy. As Fig.~\ref{fig:accHash}
shows, the length required to approach full-precision accuracy differs
across datasets. A content-addressable memory (CAM) array with a fixed row
width therefore either wastes energy on workloads that need short codes or
loses accuracy on workloads that need long ones~\cite{zhou2025charge, molom2026camformer, ni2019ferroelectric}. Supporting variable
vector dimensions requires partitioning the array into chunks that can be
concatenated on demand \cite{deepcam23}. A naive all-to-all chunk interconnect, however,
places a transmission gate (TG) between every chunk pair, so its switch
count grows quadratically with the number of chunks.

Once distances are computed, the selection stage must identify the
closest candidate. Sequential comparison takes $O(N)$ steps for $N$
candidates, while a comparator tree reduces latency to $O(\log_2 N)$ at
the cost of $N-1$ comparators. Early circuit implementations represented
distance as a current or voltage and used comparator-tree or
winner-take-all (WTA) architectures to find the extremum~\cite{ref_lazzaro, dlugosz2009low,  fernandez2013ultra, wu2017low, hikawa2016improved}. Since the original current-mode WTA circuit of Lazzaro~et al.~\cite{ref_lazzaro}, many variants have improved resolution, speed, and $k$-winner support. These remain continuous-time
analog circuits operating on current or voltage magnitudes~\cite{rahiminejad2019low}, however, and
their energy and area scale poorly as the candidate pool grows.

More recently, matchline (ML) discharge-based CAM designs have shown that
Hamming distance can be represented as a discharge time by
exploiting the natural discharge behavior of matchlines in NOR-type
arrays~\cite{ref_crosslayer}. The resolution of the search can be further improved by using thin flim resistor in the discharge paths~\cite{11278694}. This time-domain representation avoids the precision and area cost of analog current or
voltage encoding. These designs, however, address only distance
computation. Selecting the closest candidate still requires
converting each matchline's discharge time back into a digital or analog
value through sense amplifiers, ADCs, and comparator logic, which
reintroduces much of the overhead the time-domain representation was meant
to avoid. Moreover, matchline discharge delay depends nonlinearly on the
mismatch count and varies with cell position along the
array~\cite{ref_crosslayer}, so any selection circuit operating on these
signals must tolerate timing nonidealities.

This leaves an open problem: a similarity search engine that selects the
nearest candidate exactly and in a single shot, directly from time-domain
distance signals, without ADCs or comparator trees, while supporting the
variable vector dimensions that real workloads demand. We address this
problem with an energy-efficient, fast, and scalable time-domain
similarity search engine. Our key contributions are:

\begin{itemize}
  \item \textbf{Reconfigurable chunk interconnect.} We partition the CAM
  array into chunks joined by a sparse TG interconnect that supports
  variable vector dimensions through multiple connection configurations.
  
  \item \textbf{Time-domain top-1 selection.} We propose a top-1 selection
  circuit that operates directly on matchline discharge timing: the
  candidate whose distance signal transitions earliest, i.e., the most
  similar candidate, is captured in a single latching operation. The
  circuit uses triggered level-sensitive latches, which require fewer
  transistors than edge-triggered latches and provide a tunable latching
  window. It requires only a monotonic distance-to-time mapping, so it is
  agnostic to how the timing signal is generated and applies to any
  distance metric with a time-domain representation.

  \item \textbf{Counter-controlled fixed-radius search.} A counter sets
  the latching-window duration, so the same circuit retrieves every
  candidate whose time-distance falls within a programmable radius of the
  top-1 candidate. This extends exact top-1 selection to fixed-radius
  neighbor retrieval without additional comparison hardware, and provides
  a knob to absorb discharge-timing nonidealities.
\end{itemize}

The rest of the paper is organized as follows.
Section~\ref{sec:background} reviews LSH-based CAM search and motivates
our design. Section~\ref{sec:method} presents the reconfigurable chunk
interconnect, the time-domain selection circuit and fixed radius search.
Section~\ref{sec:experiment} describes the evaluation methodology and results,
and Section~\ref{sec:conclusion} concludes.
\vspace{-5pt}
\section{Background and Motivation}
\label{sec:background}

\subsection{LSH-Based Similarity Search}
\vspace{-0pt}
\label{sec:bg_lsh}
Similarity search retrieves the stored entry closest to a query under a
distance metric. Computing cosine
or dot-product similarity over high-dimensional floating-point embeddings
is costly in both energy and data movement. Sign random projection (SRP),
a locality-sensitive hashing (LSH) scheme~\cite{charikar02}, maps an
embedding $\mathbf{x}\in\mathbb{R}^{d}$ to a $k$-bit code
$h(\mathbf{x}) = \mathrm{sign}(\mathbf{R}\mathbf{x})$, where
$\mathbf{R}\in\mathbb{R}^{k\times d}$ has i.i.d.\ Gaussian entries. Each
bit disagrees with probability $\theta/\pi$, where $\theta$ is the angle
between the two vectors, so the Hamming distance (HD) yields the unbiased
estimate
\begin{equation}
  \hat{\theta}(\mathbf{x},\mathbf{y}) = \frac{\pi}{k}\,
  \mathrm{HD}\big(h(\mathbf{x}),h(\mathbf{y})\big),
  \qquad
  \mathrm{Var}[\hat{\theta}] = \frac{\theta(\pi-\theta)}{k}.
  \label{eq:srp}
\end{equation}
Cosine similarity follows directly from $\hat{\theta}$; dot products
additionally require the vector norms. Eq.~(\ref{eq:srp}) exposes the
central trade-off: estimation error shrinks as $1/\sqrt{k}$, while
storage, search energy, and latency grow with $k$.

\subsection{Hamming Distance in Content-Addressable Memory}
\label{sec:bg_cam}
Content-addressable memories (CAMs) compare a query against all stored
words in parallel~\cite{pagiamtzis06}. In a NOR-type CAM, each mismatching
cell opens a discharge path on the precharged matchline (ML), so the ML
discharge rate grows with the number of mismatches. The discharge time of
each row therefore encodes its HD to the query, and all rows are evaluated
in a single search. This has made CAMs an attractive substrate for
LSH-based search: binary TCAMs have been used for few-shot
learning~\cite{ni19}, multi-bit CAMs have been proposed to recover the
accuracy lost to binarization~\cite{kazemi21}, and threshold-based
approximate-match CAMs have been demonstrated in silicon~\cite{hdcam25}.
Nearly all of these designs fix the word length, and therefore
the hash length $k$, at design time.
\begin{figure}[b]
    \centering
    \vspace{-15pt}
    \includegraphics[width=\linewidth]{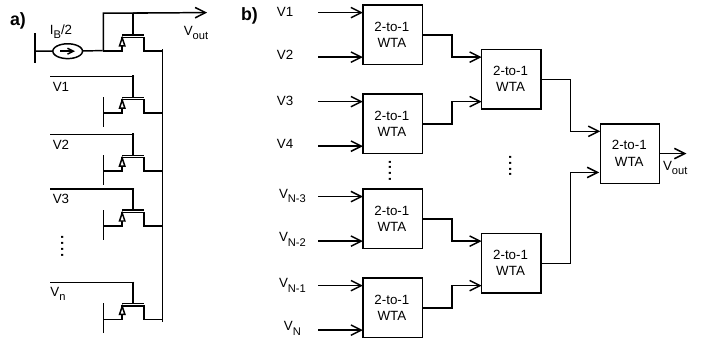}
    \vspace{-15pt}
    \caption{Traditional WTA architecture. a) parallel inputs b) tree like.}
    \vspace{-5pt}
    \label{fig:top-1_conv}
\end{figure}
\subsection{Motivation 1: No Single Hash Length Fits All Workloads}
\label{sec:mot_length}
Because the estimation error in Eq.~(\ref{eq:srp}) matters only relative
to the angular separation between classes, the hash length needed to
approach software accuracy depends on the dataset.
Fig.~\ref{fig:accHash} shows top-1 accuracy versus $k$ for CIFAR-10,
CIFAR-100, Fashion-MNIST, and Language datasets.
A fixed-length array must therefore either be provisioned for the most
demanding workload, wasting search energy on the others, or be provisioned
for a smaller $k$ and lose accuracy on harder datasets. Supporting
variable vector dimensions lets each workload run at its own
accuracy--energy operating point.

\subsection{Motivation 2: Cost of Variable-Length CAM Arrays}
\label{sec:mot_reconfig}
Length reconfiguration has been shown at the architecture level:
DeepCAM~\cite{deepcam23} chains four 256-bit CAM segments with TGs to support 256--1024-bit words. Such a fixed series chain offers
few configurations, while mapping arbitrary-dimension vectors onto a larger
chunk pool needs a more flexible interconnect. The most flexible option, an
all-to-all fabric, places a TG between every chunk pair, so switch count and
area grow quadratically with the number of chunks.
Reconfiguration also alters ML timing. To first order, a row with $m$
mismatches out of $k$ active bits discharges its ML by $\Delta V$ in
\begin{equation}
  t_d(m,k) \approx
  \frac{\big(C_{\mathrm{fix}} + k\,C_{c} + n_{\mathrm{seg}}C_{\mathrm{TG}}\big)\,\Delta V}
       {m\,I_{\mathrm{on}} + (k-m)\,I_{\mathrm{off}}},
  \label{eq:td}
\end{equation}
where $C_{c}$ is the per-cell ML capacitance, $C_{\mathrm{fix}}$ the
sensing and wiring load, $n_{\mathrm{seg}}$ the number of connected chunks,
$C_{\mathrm{TG}}$ the per-switch load, and $I_{\mathrm{on}}$, $I_{\mathrm{off}}$
the mismatch and leakage currents. Since $t_d$ is nonlinear in $m$, the gap
between the best and second-best rows, which a top-1 circuit must resolve,
shrinks as $m$ grows. Both $t_d$ and this gap also depend on $k$ and
$n_{\mathrm{seg}}$, and TG on-resistance adds a connection-dependent delay
not captured by Eq.~(\ref{eq:td}). Hence every removed TG saves area and
timing perturbation, and the selection circuit must tolerate the residual
shift.
\begin{figure*}
    \centering
    \vspace{-20pt}
    \includegraphics[width=\textwidth]{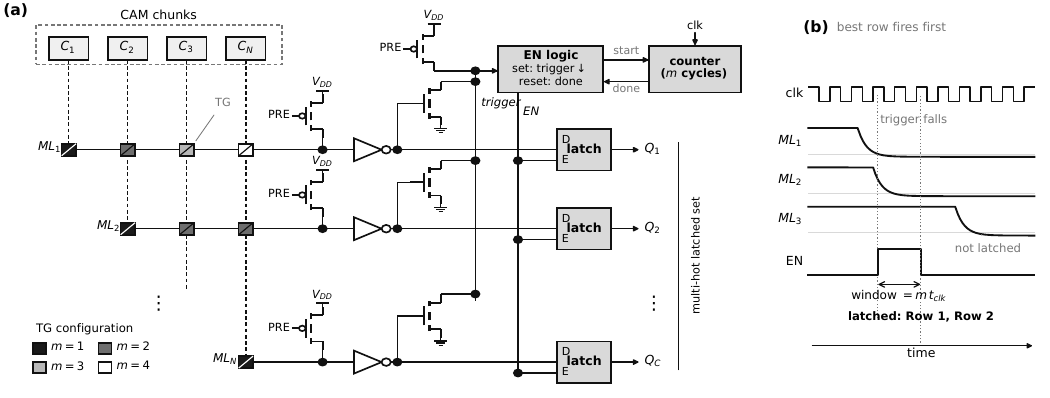}
    \vspace{-25pt}
    \caption{Proposed similarity search method: multiple hashing width support through TG based reconfiguration. Top-1 selection method with fixed radius search. ML wise pre-charge scheme with discharge into CAM chunks represents the distance in time domain. The trigger node falls at first fire and must stay separate from the MLs to keep the row wise distance. }
    \vspace{-20pt}
    \label{fig:prposed_method}
\end{figure*}

\subsection{Top-1 Selection in CAM Arrays}
\label{sec:bg_top1}
Conventional top-1 selection is digital: each ML is digitized by an ADC or
multi-cycle sense amplifier~\cite{ni19} and reduced by a comparator tree,
so $N$ converters and $N{-}1$ comparators dominate area and energy; serial
scanning saves area, but its latency grows linearly with $N$.

Analog winner-take-all (WTA) circuits avoid digitization. Global-competition
designs~\cite{ref_lazzaro} (Fig.~\ref{fig:top-1_conv}a) suppress all losers
through a shared node and are compact, but slow down and lose resolution as
$N$ grows. Tree-based designs~\cite{smedley1995scalable}
(Fig.~\ref{fig:top-1_conv}b) ease matching but need $N{-}1$ two-input cells
over $\log_2 N$ stages. Both operate on current or voltage, so ML discharge
time must first be converted back to the analog domain.

Time-domain WTAs instead detect the earliest transition, using delay
amplification with positive feedback~\cite{rahiminejad2019low}, group
search~\cite{shadmehri2024low}, or global inhibition~\cite{seol2023compact}.
Though closest to the ML discharge race, they are evaluated only as
standalone blocks, not with CAM arrays, and, like the approaches above,
return exactly one winner. When the top two rows are separated by a small
gap, as Eq.~(\ref{eq:td}) predicts for large $m$, or when all near
neighbors are needed, retrieving every candidate within a programmable
radius of the best match is more useful.

\label{sec:bg_summary}
\noindent\textbf{Design Goals.} 
Variable vector dimensions are needed to match each workload's
accuracy--energy trade-off, but flexible chunk interconnects cost switches
and perturb ML timing, and existing top-1 schemes digitize every row,
serialize the search, or scale poorly, while returning only a single
winner. This work addresses these issues with a sparse reconfigurable chunk
interconnect, a top-1 circuit of triggered level-sensitive latches that
operates directly on ML discharge timing, and a counter-controlled latching
window that extends top-1 selection to fixed-radius search.
\section{Proposed Top-1 Selection Methodology}
\label{sec:method}

\subsection{Overview and Operating Principle}
\label{sec:method_overview}

Fig.~\ref{fig:prposed_method} shows the proposed associative-search engine.
Stored hashes are held in CAM array rows. The cells are grouped into chunks whose interconnect can be reconfigured (Sec.~\ref{sec:tg}), so one array can supports several hash dimensions. Each row owns a matchline (ML), which is pre-charged to $V_{DD}$ before a search. During evaluation, every cell whose stored bit matches the query bit opens a discharge path to ground. A row with Hamming distance $\mathrm{HD}$ therefore has $n=N-\mathrm{HD}$ conducting paths, and the best-matching row, with the most paths, discharges first.

To a first order, the ML falls through a threshold $V_{th}$ that trips the inverter output which is connected at the end of each ML. The discharge time to reach the threshold, 
\begin{equation}
t_{\mathrm{dis}} \propto \frac{R\,C_{\mathrm{cell}}\,N}{N-\mathrm{HD}},
\label{eq:tdis}
\end{equation}
where $R$ is the resistance of one path where we use the thin film resistor as presented in~\cite{11278694} and $C_{\mathrm{cell}}$ is the ML capacitance per cell.
Equation~(\ref{eq:tdis}) shows the two properties that the rest of the design relies on.
First, distance is encoded in time, so ranking rows reduces to finding which rows fire first.
Second, adjacent distances differ in time by roughly $t_{\mathrm{dis}}/n$, which becomes smaller for longer hashes and for rows that already have many conducting paths.
This sets the timing resolution that the selector needs (Sec.~\ref{sec:method_window}).
The evaluation in Sec.~\ref{sec:experiment} uses simulated discharge times and not Eq.~(\ref{eq:tdis}), which ignores transistor on-resistance and leakage.

\subsection{Reconfigurable CAM Chunks with Transmission-Gate}
\label{sec:tg}

\begin{figure}[t]
    \centering
    \vspace{-5pt}
    \includegraphics[width=\linewidth]{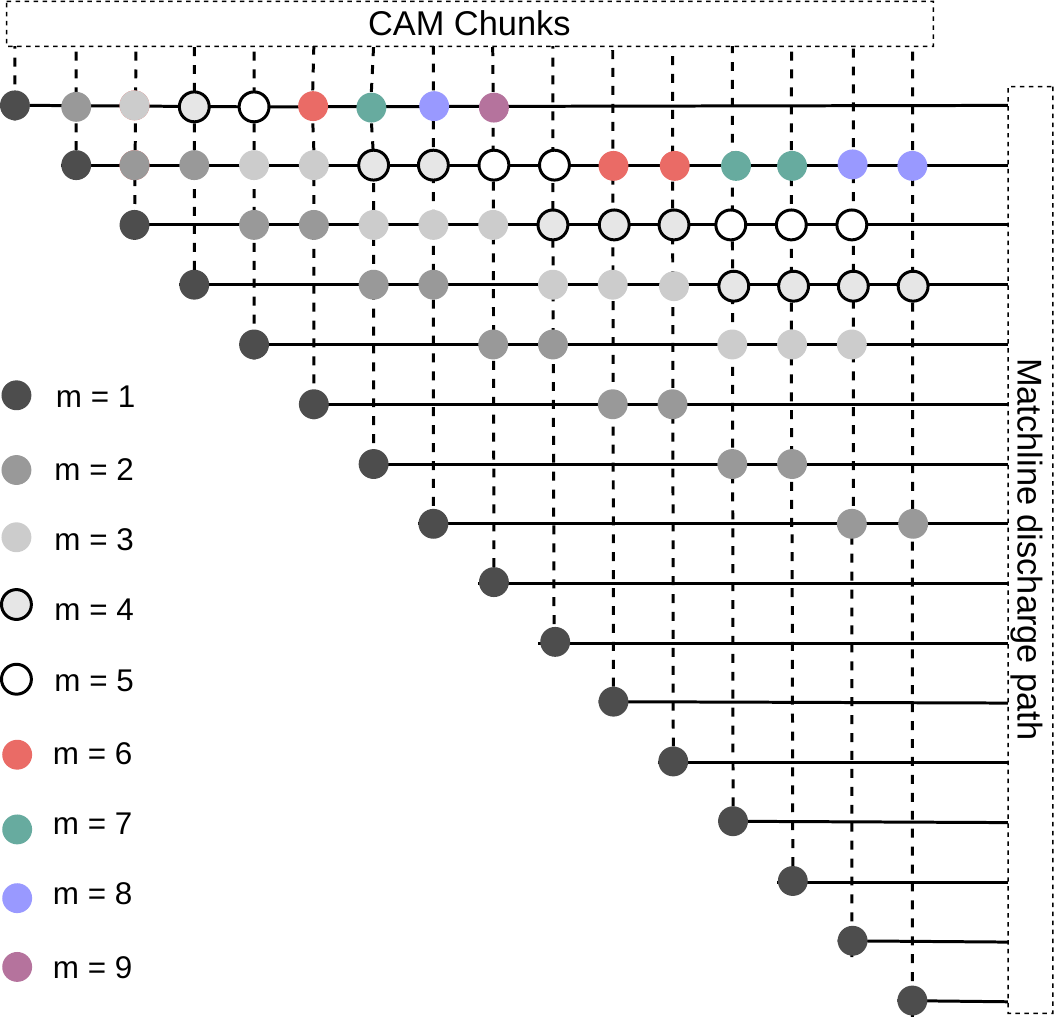}
    \vspace{-25pt}
    \caption{Proposed interconnect switch based on transmission gate to support multiple hashing length within an array. }
    \vspace{-20pt}
    \label{fig:prop_reconfig_connectivity}
\end{figure}

Supporting different hash dimensions with one array requires the CAM to be split into $N$ chunks that can be joined into longer words.
Allowing any chunk to connect to any other needs an all-to-all network of $N^2$ transmission gates (TGs), which is costly in area and adds capacitance to the ML.
We instead support a limited set of $m$ connection configurations, and the number of TGs for $N$ chunks is
\begin{equation}
TG = \sum_{j=1}^{m} \left( \sum_{i=1}^{\min\left(\lfloor \frac{N}{j} \rfloor, j-1\right)} i + \max\left(0, \lfloor \frac{N}{j} \rfloor - j + 1\right) j \right)
\label{eq:tg}
\end{equation}
where m is the maximum connection per sensing line and N is maximum number of CAM chunk in the array available. The count grows roughly linearly with $N$ for fixed $m$, while all-to-all grows quadratically, and $m$ cannot exceed $N$. Fig.~\ref{fig:prop_reconfig_connectivity} illustrates the connectivity and Sec.~\ref{sec:exp_tg} evaluates the saving.

\subsection{Time-Domain Top-1 Selection}
\label{sec:method_top1}

The selector must find the first-firing row and report its index without digitizing any distance.
It has per-row and shared parts, as shown in Fig.~\ref{fig:prposed_method}.

\textbf{Per-row sensing and capture.}
Each ML has a precharge PMOS and a minimum-size sense inverter, and the inverter output drives the data input of a level-sensitive latch.
The latch is transparent while its enable (EN) is high and holds its value afterwards, so a row is captured if its sense output has risen by the time EN falls.
It needs fewer transistors than the edge-triggered flip-flop that a conventional time-to-digital design would use, and the width of the transparent period is set by EN instead of by a clock edge.
This is what makes the latching window adjustable.

\textbf{First-fire detection and output.}
Each row also drives the gate of a pull-down NMOS whose source is grounded and whose drain connects to a shared trigger node.
When the first row fires, its sense output turns its NMOS on and pulls the trigger node low, which starts the window through the EN logic.
This dynamic wired-OR adds one transistor per row and no gate delay, whereas a static OR tree over the $C$ sense outputs would add area and delay that grow with $C$ on the path that starts the window.
After the window closes, the latches hold a multi-hot code, with one bit per row, in which every row that fired inside the window is set.
No priority encoder is needed, because the multi-hot code is the output for both top-1 and radius queries.

\textbf{Two precharge nodes.}
The design precharges two kinds of node, and they need separate PMOS devices.
Each ML is a separate capacitor that must start at $V_{DD}$ so that its discharge time carries the row's distance, so each ML has its own precharge PMOS and a single device cannot serve them, since it would tie the MLs together.
The trigger node is one shared node that must also start at $V_{DD}$, so that any row's NMOS can pull it low, and it has a single precharge PMOS.
The two do not interfere: while the MLs are precharged, the sense outputs are low and every trigger NMOS is off, so the trigger PMOS drives no contention, and both precharge devices are off during evaluation.

The trigger node is isolated from the MLs by the sense inverters, so it does not load them.
Its drawback is that it is dynamic.
It must hold its charge for the evaluation time of a few nanoseconds, and the leakage of the off NMOS devices on it grows with the number of rows.

Only the precharge PMOS, sense inverter, trigger NMOS and latch grow with the number of MLs, while the trigger node, its PMOS, the EN logic and the counter are shared, which keeps the readout area to a few $\mu$m$^2$ per row (Sec.~\ref{sec:exp_cmp}). Because the readout only senses edges, it draws no static current, and the energy it consumes is bounded by the time to the decision.

\subsection{Counter-Based Variable Window and Fixed-Radius Search}
\label{sec:method_window}

The EN logic sets EN when the trigger node falls, so the latches become transparent immediately and follow their sense outputs, and it starts a counter on a 20\,GHz clock ($t_{\mathrm{clk}}=50$\,ps).
When the counter has counted $m$ cycles, it signals done, the EN logic resets EN, and the latches hold.
The window therefore has a programmable width of $m\,t_{\mathrm{clk}}$, and rows that fire during it are captured.

With $m=1$, the latch holds only rows that fire within one clock cycle of the winner, which returns the top-1 row.
Rows whose firing times differ by less than $t_{\mathrm{clk}}$ cannot be separated, so the clock period is the resolution of the selector.
Larger $m$ widens the window so that it also latches rows near the winner.
If $k_j=\lfloor t_j/t_{\mathrm{clk}}\rfloor$ is the clock cycle in which row $j$ fires, with the cycle stamped to the clock resolution, and $k_{\mathrm{top}}$ is the cycle of the first fire, the window returns the set
\begin{equation}
S_m=\{\,j\;:\;k_j\le k_{\mathrm{top}}+m\,\},
\label{eq:radius}
\end{equation}
that is, all rows within a time radius $R=m\,t_{\mathrm{clk}}$ of the top-1.
This set is always a prefix of the rows sorted by Hamming distance, so it corresponds to a radius $r$ around the best match in Hamming distance, $\{j:\mathrm{HD}_j\le \mathrm{HD}_{\min}+r\}$.
Because the discharge time per distance step depends on $N$ (Eq.~(\ref{eq:tdis})), the same $R$ maps to a different $r$ for each hash dimension.
Time radius is therefore a hash-length-independent way to set the size of the neighborhood, and a single piece of hardware serves both top-1 and radius queries.
Sec.~\ref{sec:exp_latch} and Sec.~\ref{sec:exp_radius} evaluate the accuracy of the top-1 and radius modes.
\begin{figure}[t]
    \centering
    \vspace{-15pt}
    \includegraphics[width=\linewidth]{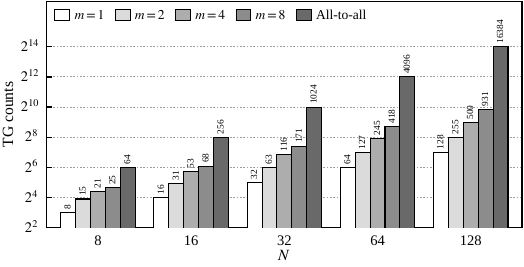}
    \vspace{-25pt}
    \caption{Proposed method configuration cost for different connectivity and comparison with all-to-all connectivity.}
    \vspace{-20pt}
    \label{fig:tg_cost_comp}
\end{figure}
\section{Experimental Evaluation}
\label{sec:experiment}
\vspace{-5pt}
\subsection{Setup}
\label{sec:exp_setup}

\textbf{Circuit and variation.}
We simulate at transistor level with HSPICE in TSMC 28HPC+ (TT, 25\,$^\circ$C, 0.9\,V).
A CAM row has $N$ paths, each a resistor $R_i\sim\mathcal{U}[4.5,5.5]\,\mathrm{M\Omega}$ in series with a 200\,nm/30\,nm NMOS that conducts on a bit match, so the best-matching row discharges first. The ML carries 0.15\,fF/cell. We run 20 local-mismatch Monte Carlo chips, each with 1000 queries. 

\textbf{Workloads.}
Queries are binary LSH hashes of MobileNetV2 features (CIFAR-10, CIFAR-100, FashionMNIST) and of a language-identification benchmark (LANG). The class wise feature are extracted from learned model and binarized through LSH. 

\textbf{Baselines and metrics.}
Three baselines read the same array: a current-mode WTA tree, a parallel WTA, and per-row ADCs with a digital comparator tree, each sized with a three-point sweep.
Energy runs from evaluation start to a latched index, includes array and readout, and excludes search-line drive and the clock source.
Latency is the median time to a stable index.
Area is readout-only.
Accuracy is the probability that the selected row has the minimum Hamming distance.
Top-1 fidelity is the fraction of queries whose latched set equals the ideal top-1 set.

\subsection{Reconfigurable Connectivity Cost}
\label{sec:exp_tg}

We quantify the cost of reconfiguring the CAM into chunks with the number of transmission gates (TGs) needed to support $m$ connection configurations over $N$ chunks, evaluated with the closed-form count of Sec.\ref{sec:method} against an all-to-all network that needs $N^2$ TGs (Fig.~\ref{fig:tg_cost_comp}).
For $N=16$ CAM chunks, supporting up to four connection configurations ($m{=}4$) needs 53 TGs instead of 256, a 79\% reduction; $m{=}1$, 2 and 8 need 16, 31 and 68 TGs (94\%, 88\% and 73\% fewer).
The saving grows with $N$: at $m{=}4$ it is 67\% for $N{=}8$, 89\% for $N{=}32$, 94\% for $N{=}64$ and 97\% for $N{=}128$ (500 vs.\ 16384 TGs), because the TG count grows roughly linearly in $N$ for a fixed $m$ while all-to-all grows quadratically.
The cost also grows with $m$ and the benefit is smaller at small $N$, where $m$ is limited to $N$.

\subsection{Comparison with Existing Top-1 Selection Schemes}
\label{sec:exp_cmp}

Table~\ref{tab:top-1_cmp} compares the proposed selector with three current-domain baselines that read the same array.
Against the best baseline on each metric, it is 17--30$\times$ smaller, uses 5.8--7.3$\times$ less energy and is 8--13$\times$ faster, which gives a 46--129$\times$ better energy-delay product.
Its latency stays at 1.1--1.4\,ns with additional 1ns pre-charge phase for each query, a few clock cycles, while the baselines need 11--30\,ns for WTA settling or for ADC conversion followed by a comparator tree.

These gains follow from where each scheme pays.
The current-domain readouts draw static row current for the whole evaluation and need an analog competition node or an ADC for every row.
The time-domain readout converts distance to when a row fires, so one inverter and one latch per row suffice, and the dominant cost is the ML charge lost before the first fire (30\% of the energy on CIFAR-10), not the readout.

Accuracy is competitive but not best.
Ours matches the WTA tree and trails the ADC design, which is the most accurate in every block, but the ADC design needs 27$\times$ the area and 11$\times$ the energy and latency on CIFAR-100.
Most of the gap to the ideal readout comes from the many-class workloads (16 points on CIFAR-100, 8 on LANG), where the best and runner-up rows differ by only one or two conducting paths, below the 50\,ps timing resolution under local mismatch (Sec.~\ref{sec:exp_latch}).
The row selected in these cases is typically a near neighbour of the true winner, the case that the fixed-radius search of Sec.~\ref{sec:exp_radius} is designed to handle.

\begin{figure}[t]
\centering
\vspace{-15pt}
\includegraphics[width=\columnwidth]{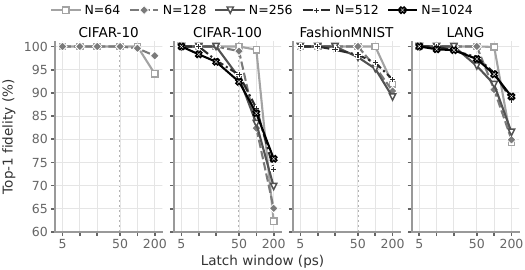}
\vspace{-20pt}
\caption{Top-1 fidelity versus latch window for hash lengths $N=64$--1024 on four datasets. The dashed line marks the 50\,ps window (one 20\,GHz cycle).}
\vspace{-20pt}
\label{fig:latch_sweep}
\end{figure}

\begin{figure}[b]
\centering
\vspace{-15pt}
\includegraphics[width=\linewidth]{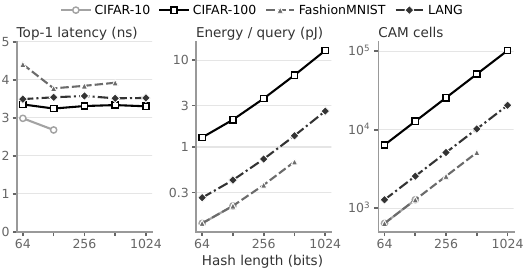}
\vspace{-20pt}
\caption{Top-1 latency, energy per query and CAM cell count versus hash length for four datasets (match-discharge scheme, 50\,ps window).}
\vspace{-5pt}
\label{fig:dim_tradeoff}
\end{figure}

\begin{figure*}[t]
\centering
\vspace{-20pt}
    \includegraphics[width=\textwidth]{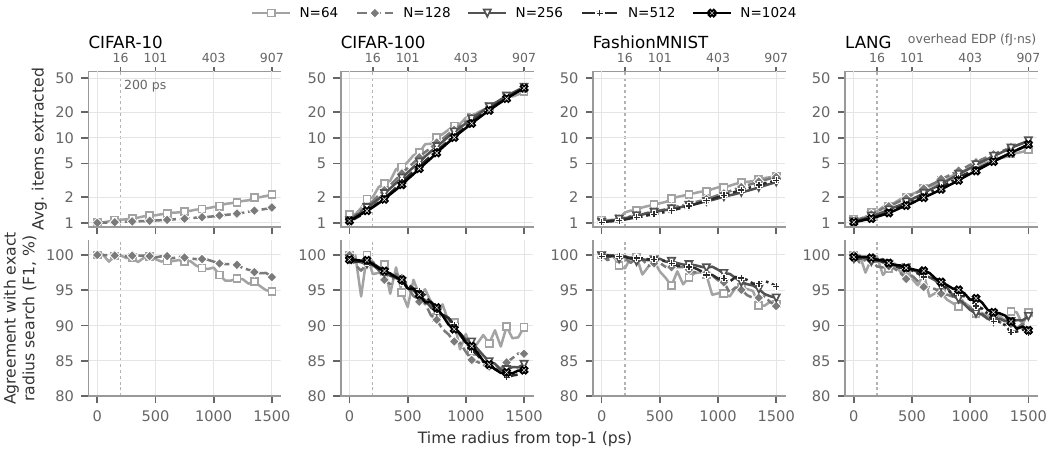}
    \vspace{-25pt}
    \caption{Fixed time-radius search around the top-1 with clocked sensing ($t_{clk}$ = 50 ps). Top: average number of items extracted vs. time radius. Bottom: fraction of queries whose extracted set exactly equals the best-matching fixed-radius Hamming search. The dashed line marks 200 ps (4 cycles).}
    \vspace{-15pt}
    \label{fig:radius}
\end{figure*}

\begin{table}[t]
\centering
\vspace{-5pt}
\caption{Top-1 readout comparison on the same 28\,nm matchline array.}
\vspace{-5pt}
\label{tab:top-1_cmp}
\scriptsize
\renewcommand{\arraystretch}{1.08}
\setlength{\tabcolsep}{5pt}
\begin{tabular}{lrrrr}
\toprule
\textbf{Scheme} & \textbf{Area($\mu$m$^2$)} & \textbf{Energy(pJ)} & \textbf{Latency(ns)} & \textbf{Accuracy(\%)} \\
\midrule
\multicolumn{5}{l}{\textbf{\hfill CIFAR-10 $HashLength{=}128,\ Classes{=}10$}} \\
\midrule
WTA tree\cite{smedley1995scalable} & 1043 & 3.74 & 19.39 & 98.8 \\
Parallel WTA\cite{ref_lazzaro} & 1952 & 3.79 & 22.00 & 99.7 \\
ADC + tree\cite{ni19} & 2525 & 6.34 & 14.10 & \textbf{99.9} \\
\textbf{This work} & \textbf{60} & \textbf{0.51} & \textbf{1.10} & 99.0 \\
\midrule
\multicolumn{5}{l}{\textbf{\hfill  LANG $HashLength{=}256,\ Classes{=}20$}} \\
\midrule
WTA tree\cite{smedley1995scalable} & 3706 & 18.05 & 22.71 & 91.5 \\
Parallel WTA\cite{ref_lazzaro} & 3980 & 7.71 & 11.21 & 96.9 \\
ADC + tree\cite{ni19} & 4774 & 13.85 & 15.10 & \textbf{97.9} \\
\textbf{This work} & \textbf{125} & \textbf{1.34} & \textbf{1.39} & 91.1 \\
\midrule
\multicolumn{5}{l}{\textbf{\hfill  CIFAR-100 $HashLength{=}256,\ Classes{=}100$}} \\
\midrule
WTA tree\cite{smedley1995scalable} & 18300 & 116.10 & 29.55 & 80.3 \\
Parallel WTA\cite{ref_lazzaro} & 23100 & 41.80 & 11.85 & 94.7 \\
ADC + tree\cite{ni19} & 19180 & 65.36 & 16.10 & \textbf{97.0} \\
\textbf{This work} & \textbf{701} & \textbf{5.89} & \textbf{1.42} & 82.5 \\
\bottomrule
\end{tabular}
\vspace{-20pt}
\end{table}

\subsection{Impact of the Latching Window}
\label{sec:exp_latch}

Fig.~\ref{fig:latch_sweep} sweeps the latch window from 5 to 200\,ps.
The window is the smallest time gap the selector can resolve: rows that fire within one window of the top-1 are latched together, so top-1 fidelity drops once the gap between the winner and the runner-up becomes smaller than the window.
That gap shrinks in two cases, which explains the trends in the figure.
With more classes (CIFAR-100), more competitors crowd near the winner.
With longer hashes, each Hamming-distance step corresponds to a smaller time step.
Accordingly, CIFAR-10 stays at 100\% up to 50\,ps for every $N$, whereas CIFAR-100 with $N\ge256$ falls to 92--94\% at 50\,ps.
Fidelity is at least 96.7\% on every dataset at 20\,ps.
We use one 20\,GHz clock cycle (50\,ps) as the default window because it balances clock speed against fidelity.
Beyond that point the latched set grows to several near neighbours, which Sec.~\ref{sec:exp_radius} exploits deliberately.

\subsection{Scaling with Hash Dimension}
\label{sec:exp_dim}

Fig.~\ref{fig:dim_tradeoff} shows the cost of changing the hash dimension $N$.
Top-1 latency stays at about 3--4\,ns across a 16$\times$ range of $N$.
The reason is that the ML capacitance and the number of conducting paths of the best-matching row both grow in proportion to $N$, so their ratio, which sets the discharge time, stays constant.
Energy per query grows linearly with $N$, from 0.13 to 13\,pJ for CIFAR-100 over the sweep, because it is dominated by recharging the ML, which is 59\% of the energy at $N{=}64$ and 96\% at $N{=}1024$.
The fixed per-row latch energy becomes negligible at large $N$.
Energy per CAM cell therefore stays nearly constant, so supporting a wider hash costs only array cells and ML energy, with no extra latency and no change to the readout.

\subsection{Fixed-Radius Search around the Top-1}
\label{sec:exp_radius}
With a programmable window counter, the same hardware returns the top-1 and
all rows within a time radius $R=m\,t_\mathrm{clk}$ of the first-firing row.
Fig.~\ref{fig:radius} sweeps $R$ from 0 to 1500\,ps (0--30 cycles), showing
the average number of returned rows (top) and the F1 agreement with an exact
Hamming-radius search $E_r=\{j:\mathrm{HD}_j\le \mathrm{HD}_{\min}+r\}$ at
the best-matching $r^*$ (bottom).
The returned set grows roughly exponentially with $R$ and is nearly
independent of $N$, so $R$ sets the neighbourhood size regardless of hash
length. At $R=200$\,ps (4 cycles, 16\,fJ$\cdot$ns overhead EDP) and
$N\ge128$, F1 reaches 99.9\% on CIFAR-10, 98.6--99.1\% on CIFAR-100,
99.5--99.8\% on FashionMNIST, and 98.4--99.4\% on LANG, returning 1.0--1.8
rows on average and the exact set for 94--99.8\% of queries. The weakest case
is CIFAR-100 at $N{=}32$ (81\% recall), where few HD values are
distinguishable. The equivalent Hamming radius grows with $N$ (2--3 bits at
$N{=}128$, 22--26 bits at $N{=}1024$) because the discharge time per HD step
shrinks on wider MLs. At $R=1500$\,ps, F1 falls to 84--97\% as the window
latches rows whose order the 50\,ps clock cannot resolve, while overhead EDP
rises to 907\,fJ$\cdot$ns (top axis of Fig.~\ref{fig:radius}), still small
relative to ML energy.


\section{Conclusion}
\label{sec:conclusion}

Content-addressable memories offer similarity search at reduced data movement with significant energy and latency profile. The proposed top-1 selection scheme performs the top-1 selection in the directly time domain while offering extended capability to perform a fixed radius search without additional hardware overhead for the first time. The method is orthogonal to any CAM technology and enables faster, energy efficient, and scalable similarity search.

\section{acknowledgment}
This work was supported in part by CoCoSys, one of seven centers in JUMP 2.0, a Semiconductor Research Corporation (SRC) program sponsored by DARPA.

\bibliographystyle{ieeetr}
\bibliography{ref}



\end{document}